\documentclass[10pt,letterpaper,twocolumn]{article}
\usepackage[letterpaper,left=.68in,right=.68in,top=.76in,bottom=.80in,footskip=24pt]{geometry}
\usepackage{amsmath,amssymb,fontspec}
\usepackage{graphicx,booktabs,array,xcolor,caption,titlesec,balance}
\usepackage[numbers,sort&compress]{natbib}
\usepackage{hyperref}
\definecolor{link}{HTML}{136487}
\newcommand{\papertitle}{Ego2Robot: Generating Object-Centric Robot Demonstrations from Egocentric Videos with Astra}
\title{\papertitle}
\author{Jianli Sun \and Yonglin Tian}
\hypersetup{colorlinks=true,urlcolor=link,linkcolor=link,citecolor=link,pdftitle={\papertitle},pdfauthor={Jianli Sun and Yonglin Tian}}
\titleformat{\section}{\large\bfseries}{\thesection.}{.42em}{}
\titleformat{\subsection}{\fontsize{10.3}{11.5}\selectfont\bfseries}{\thesubsection.}{.42em}{}
\titlespacing*{\section}{0pt}{9pt}{4pt}
\titlespacing*{\subsection}{0pt}{6pt}{2.5pt}
\newcommand{\project}{https://spencerjlsun.github.io/ego2robot-sim/}
\newcommand{\repo}{https://github.com/spencerjlsun/ego2robot-sim}
\newcommand{\lead}[1]{\par\smallskip\noindent\textbf{#1.}\enspace}
\newcommand{\tab}[2]{\begin{table}[htbp]\centering\small\renewcommand{\arraystretch}{1.05}#1\caption{#2}\end{table}}
\begin{document}
\twocolumn[{
\centering
\vspace*{-14.805pt}
{\fontsize{17.8}{19.7}\selectfont\bfseries
Ego2Robot: Generating Object-Centric Robot Demonstrations\\
from Egocentric Videos with Astra\par}
\vspace{5.5pt}
{\large Jianli Sun\qquad Yonglin Tian\par}
\vspace{2pt}
Institute of Automation, Chinese Academy of Science\par
\vspace{3pt}
{\small\href{\project}{Project and videos}\quad$\cdot$\quad\href{\repo}{Code and experiments}\quad$\cdot$\quad\href{\project \#data}{Motion archives}\par}
\vspace{7pt}
\begin{minipage}{\textwidth}\centering
  \includegraphics[width=\linewidth]{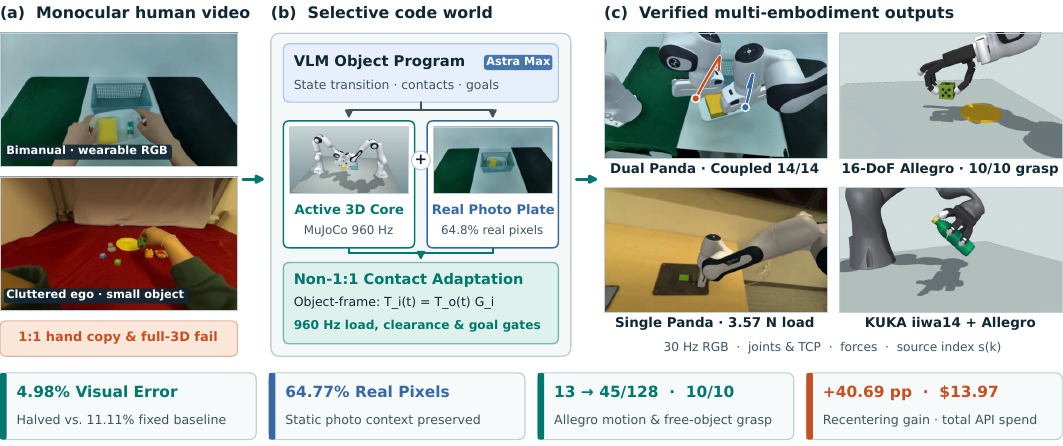}
  \captionof{figure}{\textbf{Overview of Ego2Robot.} \textbf{(a)} Monocular wearable and tabletop human videos exhibit head motion, clutter, and hand kinematics that fail under 1:1 copying or full-scene 3D reconstruction. \textbf{(b)} Our selective code world distills keyframes via GPT 6.3 Astra (Max) into an object program, simulates MuJoCo contact physics strictly for active payloads (retaining 64.8\% real background photography), and retargets contact-consistent motion across embodiments. \textbf{(c)} Verified replays span dual arms, 16-DoF Allegro hands, force-controlled surface tasks ($3.57$\,N wipe), and alternate mounts, halving localization error ($4.98\%$ vs.\ $11.11\%$) at \$13.97 API cost.}
  \label{fig:hero}\vspace{6pt}
\end{minipage}
}]

\begin{center}\vspace{-2pt}{\large\bfseries Abstract}\end{center}
\vspace{-4pt}
\noindent\emph{Converting monocular human videos into robot demonstrations remains fragile: direct hand-retargeting breaks under camera shake, contact occlusion, and human-to-robot morphology mismatch, while full-scene 3D reconstruction fails at millimeter contact tolerances in cluttered environments. Building on the multimodal spatial reasoning and program-synthesis capabilities of GPT 6.3 Astra, we present Ego2Robot, an object-centric real-to-sim replay framework that recovers task outcomes, support surfaces, and contact constraints rather than copying human joint kinematics. Ego2Robot pairs GPT 6.3 Astra object programs with selective MuJoCo simulation strictly for active interacting bodies, while keeping static clutter in a camera-registered photographic layer (retaining 64.77\% of observed pixels across 53 tabletop runs). Planned motions generalize across fixed arms, dual manipulators, and a 16-DoF Allegro hand under automated 960\,Hz physics verification and source-frame synchronization. Across 64 manipulation trajectories from public human videos, replay cuts median object center error from 11.11\% to 4.98\% of the image diagonal across 3,005 visible pairs. On two arms fitted with an Allegro hand, opposition-frame fitting lifts motion passes from 13 to 45 of 128 and preload control achieves 10/10 strict free-object grasps. Recentering from initial displacement recovers strict passes from 71 to 130 of 145 paired perturbations (+40.69\,pp), at a median 31.13\,s local runtime and \$13.97 total API cost.}

\section{Introduction}
Human egocentric and internet videos showcase diverse manipulation at far lower cost than robot teleoperation~\citep{grauman2022ego4d,shaw2022videodex}. Yet converting raw footage into robot data remains brittle: cameras shake and occlude contacts, human finger gaits lack parallel-jaw counterparts, and room-scale 3D reconstruction fails at millimeter tolerances~\citep{torne2024rialto,chen2024urdformer}.

Our core insight is to treat an object-state transition, rather than the human hand path, as the invariant unit of transfer. Carrying a loaded tray requires coupling both hands through one shared rigid transform; packing a sponge and a tube requires independent release timing; wiping a board requires continuous normal load ($3.57$\,N wipe in Fig.~\ref{fig:hero}c) rather than tracing an aerial stroke. Unlike direct hand-retargeting~\citep{qin2022dexmv,qin2023anyteleop,kareer2024egomimic} or view-synthesis methods~\citep{lepert2025phantom}, Ego2Robot pairs GPT 6.3 Astra visual-language parsing~\citep{liang2023code,mandi2025real2code} with selective MuJoCo simulation~\citep{todorov2012mujoco}, modeling only force-bearing bodies while keeping background clutter photographic.

\lead{Contributions}We make three main contributions:
\begin{figure*}[t]\centering
  \includegraphics[width=\linewidth]{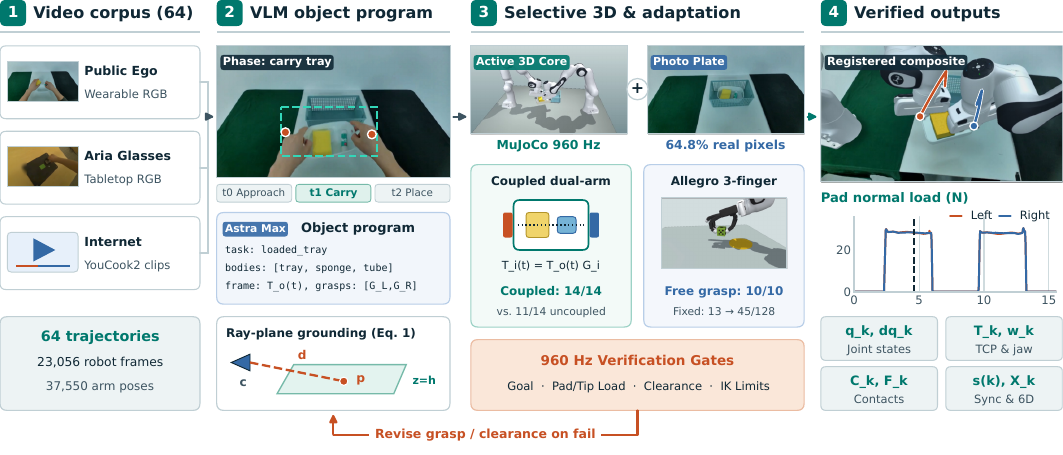}
  \caption{\textbf{Object-centric replay pipeline.} \textbf{(1)} 64 manipulation trajectories drawn from public wearable egocentric datasets, Project Aria tabletop clips, and YouCook2 internet videos. \textbf{(2)} GPT 6.3 Astra parses keyframes into a structured object program calibrated via ray--plane geometry. \textbf{(3)} Selective MuJoCo simulation models active bodies alongside the registered photo plate (64.8\% real pixels) and adapts coupled bimanual or 3-finger tripod grasps through 960\,Hz verification gates. \textbf{(4)} Exported synchronized streams align 30\,Hz video, joints, TCPs, contacts, forces, and source indices.}
  \label{fig:method}
\end{figure*}
\begin{itemize}\setlength{\itemsep}{1.2pt}\setlength{\parskip}{0pt}\setlength{\topsep}{2pt}
\item \textbf{Object-centric selective reconstruction.} Combining vision-language programs with selective physics and camera registration halves visual localization error (11.11\% to 4.98\%) while keeping 64.77\% real pixels.
\item \textbf{Embodiment-aware contact adaptation.} Non-1:1 retargeting scales across single, dual, and 16-DoF Allegro arms, lifting dexterous motion passes from 13 to 45/128 and free-object grasps to 10/10.
\item \textbf{Benchmark and audited economics.} Across 64 trajectories, 256 transfers, 870 perturbations, and 3,000 policy rollouts, we report +40.69\,pp recentering recovery, 31.13\,s local generation, and \$13.97 API cost.
\end{itemize}

\section{Related Work}
\lead{Manipulation from human video}Large-scale egocentric datasets~\citep{grauman2022ego4d} and internet kitchen clips capture rich object state changes. Retargeting approaches map detected human hands directly to robot wrists or anthropomorphic fingers~\citep{shaw2022videodex,qin2022dexmv,qin2023anyteleop}, while co-training and visual overlay pipelines replay masked human limbs or synthesize robot renders directly in pixel space~\citep{kareer2024egomimic,lepert2025phantom}. Because these methods treat the human kinematic path as primary, head motion, occlusion, or mismatched gripper morphology break force closure. Ego2Robot instead preserves only the physical object transition and replans contacts natively for each robot.

\lead{Real-to-sim and code world models}Generating executable simulation environments from visual observations has gained traction via 3D scanning~\citep{torne2024rialto}, hierarchical URDF prediction~\citep{chen2024urdformer}, and code-generation policies~\citep{liang2023code,mandi2025real2code}. Full-scene meshing remains fragile on cluttered tabletops and internet clips with narrow field of view. We take a selective stance: reconstruct only force-bearing bodies in MuJoCo~\citep{todorov2012mujoco,zakka2022menagerie} while keeping stationary clutter in a camera-registered photographic plate.

\section{Method}
\begin{figure*}[t]\centering
  \includegraphics[width=\linewidth]{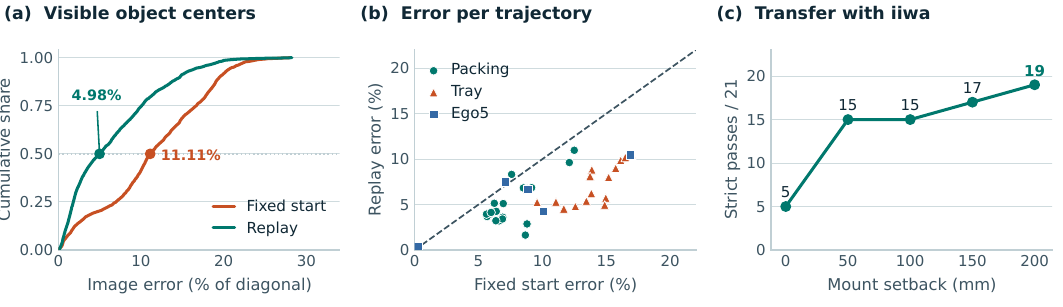}
  \caption{\textbf{Visual alignment and kinematic arm placement.} \textbf{(a)} Replay cuts median object center error across 3,005 visible pairs from 11.11\% to 4.98\% of the image diagonal. \textbf{(b)} Mean trajectory error drops below the stationary reference baseline on 36 of 39 runs. \textbf{(c)} Setting back the KUKA iiwa14 base by 200\,mm increases free-object strict passes from 5 to 19 of 21.}
  \label{fig:agreement}
\end{figure*}
\subsection{Framework Architecture and GPT 6.3 Astra Parsing}
Ego2Robot decouples data generation between a remote vision-language planner and a local physics engine (Fig.~\ref{fig:method}). GPT 6.3 Astra performs high-level semantic understanding and structured program synthesis, whereas the local MuJoCo engine handles millimeter-scale spatial grounding, 960\,Hz contact simulation, automated physics checks, and composited rendering.

Given a monocular manipulation interval, we sample chronological keyframes (such as a $4\times 3$ 12-frame contact sheet) and query GPT 6.3 Astra (`Max' reasoning effort) under a strict JSON schema with automated schema validation across up to three retries. Astra returns a compact Object Interaction Program encoding the task category and primitive shape (`box', `cylinder', or `compound'), manipulation mode (`place', `upright', coupled tray, or articulated rail), normalized 2D start and destination coordinates, event phase indices (`grasp', `lift', and `release'), embodiment-level clearance rules, and static background objects to keep in the photograph.

\lead{Camera registration and local plate synthesis}A zero-cost local color-component fit within 72\,px refines Astra's 2D landmarks before lifting contact points onto a calibrated workspace plane $z=h$. For homogeneous image point $u$, intrinsics $K$, rotation $R$, and optical center $c$, intersecting the viewing ray with $z=h$ yields:
\begin{equation}
 d=R^\top K^{-1}u,\qquad p=c+\frac{h-c_z}{d_z}d .
\end{equation}
Locally, patch inpainting removes the human hand and dynamic payload from the reference frame to form a photographic background plate, while only active payloads and support surfaces compile into MuJoCo XML. Foreground masks composite rendered robot links, 3D payloads, and contact shadows over real pixels while preserving natural occlusion.

\subsection{Local MuJoCo Execution and Closed-Loop Verification}
Consuming the grounded program, local planning operates in the object frame. Given a planned object pose trajectory $T_o(t)$ and a robot-specific grasp transform $G_i$, arm $i$ tracks
\begin{equation}
 T_i(t)=T_o(t)G_i .
\end{equation}
Shared loads (such as a tray) bind both wrists to one common $T_o(t)$, multi-object packing assigns independent schedules and release times, articulated mechanisms follow fitted rails or hinges, and surface wiping maintains normal load.

We solve joint paths via damped least-squares inverse kinematics and simulate full rigid-body contact in MuJoCo~\citep{todorov2012mujoco,zakka2022menagerie} up to 960\,Hz. Each candidate replay passes four automatic verification gates: (i) final object goal tolerance, (ii) sustained gripper pad or fingertip normal load during transport, (iii) collision-overlap bounds ($\le 1$\,mm nominal transfer), and (iv) hardware TCP, rotational, and joint velocity limits. Physical gate failures trigger automated local adjustments to grasp pose, lift clearance, or base placement, while schema or semantic mismatches trigger targeted GPT 6.3 Astra re-querying rather than accepting unphysical trajectories.

\subsection{Compositing and Synchronized Dataset Export}
Each verified 960\,Hz rollout renders registered foreground overlays onto the static photo plate at 30\,Hz alongside workcell and close-up views, mapping each control step $k$ to its source video frame index $s(k)$ via task event alignment:
\begin{equation}
 \mathcal{D}=\{s(k),q_k,\dot q_k,T_k,w_k,C_k,X_k\}_{k=1}^N ,
\end{equation}
recording joint angles $q_k$, velocities $\dot q_k$, TCP poses $T_k$, jaw openings $w_k$, binary contact flags $C_k$, object poses $X_k$ (meters and $(x,y,z,w)$ quaternions), phase labels, and multi-view MP4s.

\section{Multi-Embodiment Evaluation}
\begin{figure*}[t]\centering
  \includegraphics[width=\linewidth]{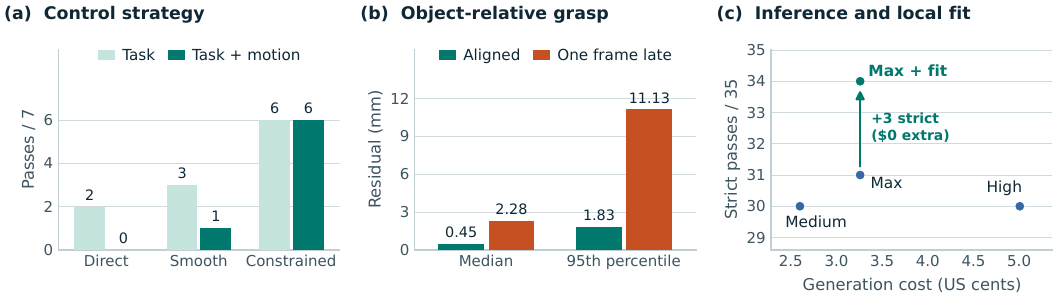}
  \caption{\textbf{Contact control, frame sync, and local grounding.} \textbf{(a)} Physics-constrained planning outperforms direct 1:1 replay and temporal smoothing across seven mechanisms. \textbf{(b)} Shifting object state by one video frame inflates grasp residual nearly fivefold. \textbf{(c)} Adding a zero-cost local color fit lifts Max strict accuracy from 31/35 to 34/35.}
  \label{fig:control}
\end{figure*}
\subsection{Benchmark Corpus}
We evaluate on \textbf{64 manipulation trajectories} spanning 23,056 robot frames and 37,550 arm samples drawn from public human video sources: wearable egocentric tabletop and factory datasets (HoyerChou, SmartDeer, and Galafinger Labs), Project Aria smart-glasses tabletop clips (EgoZero and EgoEngine), and YouCook2 internet cooking excerpts. The corpus covers dual-arm packing (19), bottle reorientation (16), loaded tray transport (15), single-object transfers (5), whisking (3), cap removal (2), surface wiping/polishing (2), fruit sorting (1), and drawer opening (1), comprising 56 newly synthesized replays alongside 8 baseline replays. Five single-object clips from Kavin60606 and suz22 form the standardized \textbf{Ego5} subset evaluated across all five controlled studies (Section~\ref{sec:ego5}).

\subsection{Visual Agreement}
To evaluate whether simulated object motion visually tracks the source demonstration, we compare segmented object centroids between synchronized human and robot frames across 39 trajectories showing at least 1,200 target pixels at $960\times540$:
\begin{equation}
 e=100\,\frac{\lVert u_{\rm human}-u_{\rm robot}\rVert_2}{\sqrt{960^2+540^2}} .
\end{equation}
Relative to a stationary baseline holding the first visible object center, \textbf{replay halves visual localization error}: across 3,005 visible frame pairs, median error drops from 11.11\% to \textbf{4.98\%} of the image diagonal (90th percentile 14.70\%), improving mean accuracy on 36/39 trajectories (Fig.~\ref{fig:agreement}a,b). Excluding endpoint deceleration windows leaves 2,604 pairs with medians of 5.54\% vs.\ 11.17\%; tightening visibility to $\ge 2{,}400$ pixels yields a \textbf{3.10\%} median across 2,084 pairs. Across 280 qualifying Ego5 pairs, replay reduces median error from 11.37\% to 7.51\%.

\subsection{Cross-Embodiment Transfer}
Keeping TCP trajectories, timing, and support planes fixed, we transfer all 64 replays onto alternative arms and grippers under tight tracking tolerances ($1$\,mm, $0.01$\,rad), velocity/workspace bounds ($0.6$\,m/s TCP, $1.5$\,rad/s rotational, $2.175$\,rad/s joint, $0.25$--$0.80$\,m reach), and $\le 1$\,mm collision overlap (Table~\ref{tab:transfer}).
\tab{\begin{tabular*}{\linewidth}{@{\extracolsep{\fill}}lrrr@{}}
\toprule
Embodiment & IK & Motion & Replanned\\\midrule
Panda + Panda hand & 64 & 64 & 64\\
iiwa 14 + Panda hand & 11 & 11 & 11\\
UR5e + Robotiq 2F-85 & 64 & 57 & 57\\
Panda + Allegro hand & 59 & 13 & 15\\
iiwa 14 + Allegro hand & 25 & 0 & 0\\\midrule
Alternate targets (256) & 159/256 & 81/256 & 83/256\\\bottomrule
\end{tabular*}}{\textbf{Cross-embodiment transfer at original mounts.} Replanning varies IK seeds and dual-arm pad assignments while keeping base placement fixed.\label{tab:transfer}}

\lead{Kinematics vs.\ mounting geometry}Both UR5e and Panda achieve 64/64 IK feasibility, with UR5e clearing 57/64 full motion checks. By contrast, KUKA iiwa14 fails workspace limits on 53/64 paths at the original Panda mount. Shifting the iiwa base back by just 100\,mm immediately recovers motion feasibility from 11 to 39/64. On 21 free-object bottle and Ego5 trials, moving the iiwa setback from 0\,mm to 200\,mm climbs monotonically from \textbf{5 to 19/21} strict motion-and-contact passes (Fig.~\ref{fig:agreement}c). Separately, solving new joint paths across 30 planar scene shifts per trajectory recovers all 1,920 transfers (vs.\ 22/1,920 with frozen joints), cutting median RMS tracking error from 8.127\,mm to \textbf{0.039\,mm}.

\subsection{Contact Timing and Mechanism Control}
\begin{figure*}[t]\centering
  \includegraphics[width=\linewidth]{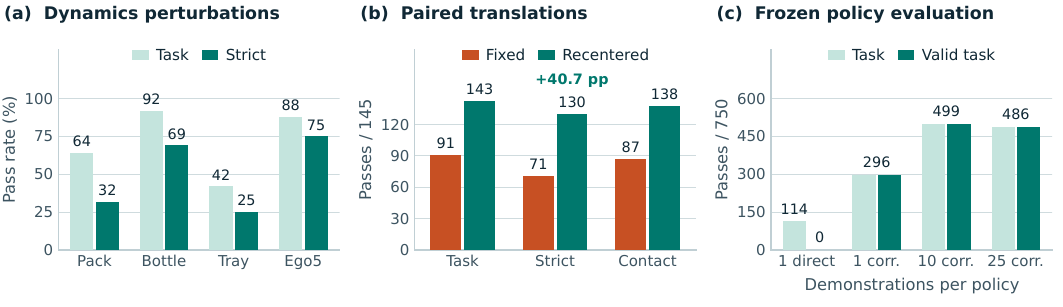}
  \caption{\textbf{Perturbation robustness and policy training.} \textbf{(a)} Strict pass rates under random 10\,mm planar shifts and mass/friction scaling across 870 trials. \textbf{(b)} Recentering grasps from initial object displacement recovers strict success across 145 paired trials (+40.69\,pp). \textbf{(c)} Valid closed-loop policy success peaks at 10--25 corrected demonstrations.}
  \label{fig:robustness}
\end{figure*}
We next isolate why physics-grounded planning outperforms open-loop kinematic imitation across four contact regimes:
\begin{itemize}\setlength{\itemsep}{1.5pt}\setlength{\parskip}{0pt}\setlength{\topsep}{2pt}
\item \textbf{Shared dual-arm loads.} On 14 loaded trays, independent wrist interpolation loses pad load in 3/14 trials, whereas coupling wrists via Eq.~(2) sustains continuous load across \textbf{14/14} transfers and cuts peak modeled overlap from 1.583\,mm to 0.573\,mm.
\item \textbf{Decoupled dual-arm release.} Packing a sponge and tube succeeds in \textbf{18/18} trials with independent release timing, whereas synchronizing both grippers at any shared onset fails all 18 trials.
\item \textbf{Single-object clearance and release.} On Ego5, naive linear interpolation and smoothing miss all 5/5 goals, while planned clearance and a fixed 65\,mm overhead rule pass \textbf{5/5}. Releasing 7--28 frames early breaks continuous transport contact in all 15 runs; releasing 28 frames late topples the upright bottle.
\item \textbf{Constrained mechanisms.} Across seven articulated/contact mechanisms (Fig.~\ref{fig:control}a), direct paths, Gaussian smoothing, and Astra constrained primitives pass 2, 3, and 6 goals respectively, dropping to \textbf{0, 1, and 6} once full motion limits are enforced (no method passes the misaligned door proxy).
\end{itemize}

\lead{Synchronization sensitivity}Anchoring each grasp relative to the simulated object frame keeps median TCP-to-object drift at \textbf{0.451\,mm} (95th percentile 1.83\,mm) across 125 grasp intervals in 60 replays. Desynchronizing the object stream by a single 30\,Hz frame increases median residual fivefold to \textbf{2.281\,mm} (95th percentile 11.13\,mm; Fig.~\ref{fig:control}b).

\subsection{Visual Inference and Local Grounding}
On 35 clips spanning packing, bottle, tray, and Ego5 tasks, we compare Medium, High, and Max reasoning efforts alongside confidence-gated routers and a zero-API-cost local color-component refinement within 72\,px of the proposal (Table~\ref{tab:inference}, Fig.~\ref{fig:control}c).
\tab{\begin{tabular*}{\linewidth}{@{\extracolsep{\fill}}lrrr@{}}
\toprule
Inference policy & Task & Strict & USD / program\\\midrule
Medium & 32/35 & 30/35 & 0.0260\\
High & 33/35 & 30/35 & 0.0501\\
Max & 34/35 & 31/35 & 0.0326\\
Medium $\rightarrow$ Max & 32/35 & 30/35 & 0.0289\\
High $\rightarrow$ Max & 34/35 & 31/35 & 0.0521\\
Max + local fit & \textbf{35/35} & \textbf{34/35} & 0.0326\\\bottomrule
\end{tabular*}}{\textbf{Visual inference and grounding ablation on 35 clips.} Adding a lightweight local visual fit lifts Max from 31/35 to 34/35 strict passes at \$0.00 extra API cost.\label{tab:inference}}
Although median output length grows monotonically from Medium (37 tokens) to High (66) and Max (127), Max averages lower cost than High (\$0.0326 vs.\ \$0.0501) because High incurred two long-output outliers (12,354 tokens on the tape measure and a 5,056-token metered parse failure, totaling \$0.73) and lower prompt-cache reuse (26.7\% vs.\ 40.7\%), while Max outperforms both Medium and High on task and strict passes. Confidence routing corrects semantic misclassifications (such as High confusing a die with a brick), and local color refinement recovers all three remaining localization misses to reach \textbf{35/35 task completion and 34/35 strict acceptance}.

\subsection{Perturbation Robustness and Policy Utility}
\begin{figure*}[t]\centering
  \includegraphics[width=\linewidth]{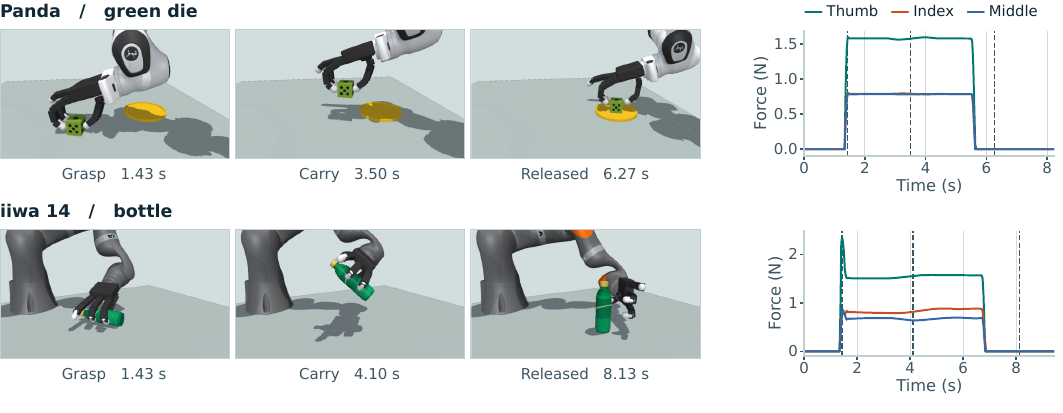}
  \caption{\textbf{Dexterous three-finger transfer on Panda and KUKA iiwa14.} Thumb--index--middle opposition frames grasp a die and upright a bottle under torque control at 960\,Hz. Vertical dashed lines link keyframe instants to measured fingertip forces.}
  \label{fig:dexterity}
\end{figure*}
To quantify closed-loop resilience, we apply 30 random physical perturbations to each of 29 nominal replays (870 trials total): $\pm 10$\,mm planar pose offsets, $[0.8, 1.2]\times$ mass/inertia scaling, and $[0.65, 1.4]\times$ finger friction scaling. Overall, 607/870 runs reach the goal and \textbf{415/870} pass strict contact and overlap gates (Fig.~\ref{fig:robustness}a: 165/240 bottles, 78/240 packing, 60/240 trays, and 112/150 Ego5).

\lead{Grasp recentering recovers robustness}When provided only the initial planar object offset while mass and friction remain unknown across 145 paired trials, replanning raises task completion from 91 to \textbf{143/145} and strict passes from 71 to \textbf{130/145}, yielding a \textbf{+40.69 percentage-point gain} (95\% bootstrap CI $[28.28, 53.10]$\,pp; Fig.~\ref{fig:robustness}b).

\lead{Downstream closed-loop policies}We also evaluate 60 frozen behavior-cloning policies trained on five tasks across 3 seeds $\times$ 50 unseen resets (3,000 MuJoCo rollouts; Table~\ref{tab:policy}, Fig.~\ref{fig:robustness}c). While unaligned direct demonstrations yield \textbf{0/750} motion-valid passes, scaling from 1 to 10 corrected demonstrations lifts valid completion from 296 to \textbf{499/750} (+27.07\,pp) and shrinks terminal error from 0.155\,m to 0.034\,m (with 25 demonstrations reaching \textbf{0.025\,m} mean error).
\tab{\begin{tabular*}{\linewidth}{@{\extracolsep{\fill}}lrrr@{}}
\toprule
Training regime & Goal & Valid task & Error (m)\\\midrule
1 direct demo & 114/750 & 0/750 & 0.481\\
1 corrected demo & 296/750 & 296/750 & 0.155\\
10 corrected demos & \textbf{499/750} & \textbf{499/750} & 0.034\\
25 corrected demos & 486/750 & 486/750 & \textbf{0.025}\\\bottomrule
\end{tabular*}}{\textbf{Closed-loop policy evaluation across 3,000 rollouts.} Corrected demonstrations eliminate invalid motion, cutting terminal error $19\times$ relative to raw 1:1 replay.\label{tab:policy}}

\subsection{Corpus Coverage and Physical Verification}
Across all 64 trajectories (19 packing, 16 bottle, 15 tray, 5 Ego5, 3 whisking, 2 cap removal, 2 surface contact, 1 fruit, 1 drawer), forward kinematics verifies all \textbf{23,056 frames and 37,550 arm samples} within hardware limits ($0.563$\,m/s peak linear, $1.476$\,rad/s rotational, $2.088$\,rad/s joint speed, $\le 2.204$\,mm contact overlap). Selective masking preserves \textbf{64.77\%} photographic area across 53 measured views (64.54\% pixel-weighted across 18,385 frames; 56.43\% on Ego5). Additional 960\,Hz stress tests verify $218.41^\circ$ open-reset cap twisting (vs.\ $112.27^\circ$ closed), 8.00\,mm insertion, and 1,193/1,200 long-horizon packing transfers.

\section{Dexterous Hand Transfer}
\subsection{Wrist Clearance and Opposition-Frame Fitting}
Mapping a parallel-jaw aperture directly onto a fixed Allegro hand synergy fails frequently because thumb abduction collides with the wrist flange ($2.86$--$3.53$\,mm overlap on iiwa across 64 trajectories). Simply limiting thumb abduction recovers seven motion passes.

\begin{figure}[htbp]\centering\includegraphics[width=\linewidth]{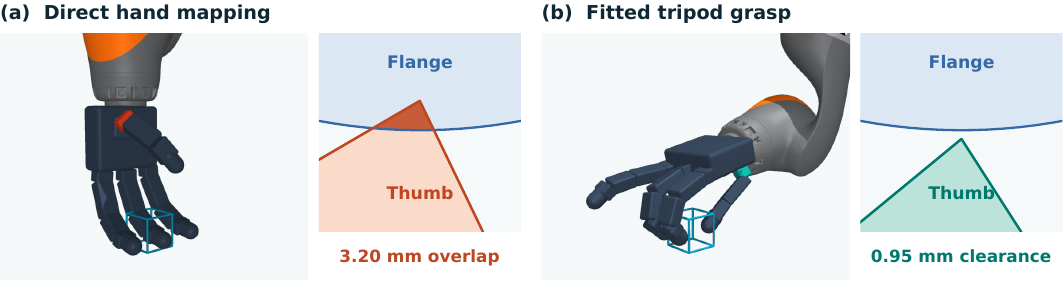}\caption{\textbf{Wrist clearance via opposition fitting.} On identical iiwa mounts and targets, three-finger opposition turns 3.20\,mm thumb--flange overlap into 0.95\,mm clearance.}\label{fig:grasp_frame}\end{figure}

To solve wrist interference systematically without changing the object path, we fit three fingertip targets on opposing object surfaces and align the center of opposition with the original grasp frame (Fig.~\ref{fig:grasp_frame}). Table~\ref{tab:allegro_fixed} shows that \textbf{opposition-frame fitting raises fixed-mount motion passes from 13 to 45 of 128} (+25.0\,pp paired gain across Panda and iiwa, recovering 33 failed paths while losing only one).
\tab{\begin{tabular*}{\linewidth}{@{\extracolsep{\fill}}lrrr@{}}
\toprule
Allegro mount & Paths & Direct & Opposition fit\\\midrule
Panda & 64 & 13 & 30\\
iiwa 14 & 64 & 0 & 15\\\midrule
Combined & 128 & 13 & \textbf{45}\\\bottomrule
\end{tabular*}}{\textbf{Fixed-mount Allegro motion checks.} All paths obey strict tracking, speed, and collision tolerances.\label{tab:allegro_fixed}}

\subsection{Torque-Controlled Free-Object Grasping}
\begin{figure*}[t]\centering
  \includegraphics[width=\linewidth]{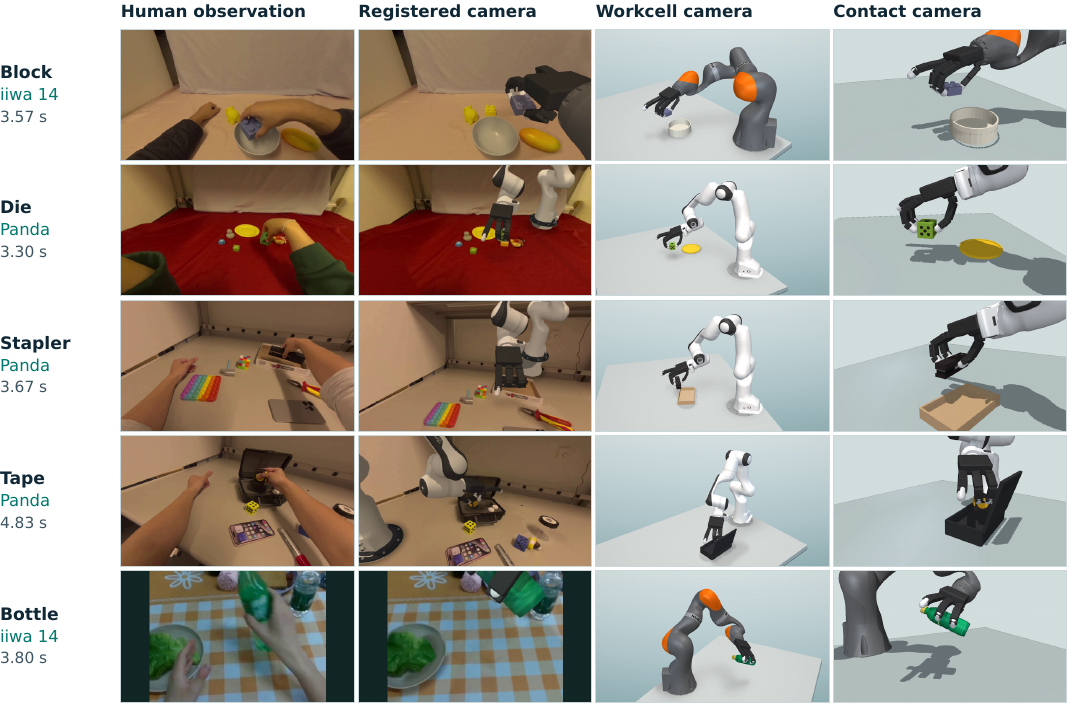}
  \caption{\textbf{Three synchronized robot cameras across Ego5 and two arms.} All streams share one 30\,Hz clock: registered source overlay retaining real clutter (column 2), full-arm workcell overview (column 3), and close-up fingertip contact (column 4).}
  \label{fig:views}
\end{figure*}
Next, we simulate unrestrained free-object dynamics across all 10 arm--object pairs (5 Ego5 objects $\times$ 2 arms) at 960\,Hz. We assign each pair a clear mounting pose, add $25$\,mm block lift clearance and a $30$\,mm bottle base offset, and combine joint position servos with a fingertip preload torque:
\begin{equation}
  \tau_{\rm load}=c^4\sum_{i=1}^3 J_i^\top n_i f_i ,
\end{equation}
where $J_i$ is the translational contact Jacobian, $n_i$ is the inward contact normal, $c$ is closure fraction, and nominal preloads are $1.2$\,N (index/middle) and $2.4$\,N (thumb), capped at $0.45$\,Nm per joint. Strict passing requires sustained three-finger force ($>0.01$\,N), drift $<3$\,mm, overlap $<1.5$\,mm, tilt $<5^\circ$, and terminal error $<9$\,mm.

\tab{\begin{tabular*}{\linewidth}{@{\extracolsep{\fill}}lrrr@{}}
\toprule
Finger control & Goal pass & Strict pass & Peak drift\\\midrule
No preload & 0/10 & 0/10 & --\\
Fixed finger span & 10/10 & 7/10 & 22.18\,mm\\
Object-specific span & \textbf{10/10} & \textbf{10/10} & \textbf{2.33\,mm}\\\bottomrule
\end{tabular*}}{\textbf{Free-object dexterous grasp trials.} Object-specific finger preload and span sustain three-finger contact across all 40,714 loaded steps.\label{tab:hand_trials}}

Without preload, the hand lifts zero objects (Table~\ref{tab:hand_trials}). Adding preload achieves 10/10 goal completion, and widening index--middle span from 34\,mm to 62\,mm for wider payloads (stapler and bottle) lifts strict acceptance to \textbf{10/10} while slashing peak in-hand drift nearly tenfold (from 22.18\,mm to \textbf{2.33\,mm}; max final error 4.28\,mm).

\subsection{Multi-View Synthesis and Arm Occlusion}
Rendering each of the 10 Allegro trajectories from three cameras at 30\,Hz exposes trade-offs between realism and visibility (Fig.~\ref{fig:views}). In the registered ego view, the target object remains visible in 1,993/2,552 frames ($\ge 1{,}200$ pixels in 1,631 frames), while the close-up contact camera captures fingertip forces hidden behind the forearm.
\begin{figure}[htbp]\centering\includegraphics[width=\linewidth]{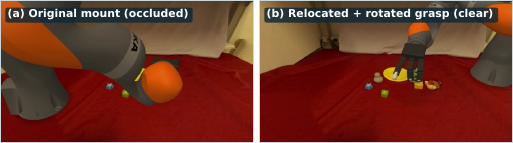}\caption{\textbf{Mitigating arm occlusion via base and grasp placement.} Relocating the iiwa base and reversing opposing finger assignment removes proximal arm occlusion at the identical timestep and camera view.}\label{fig:installation}\end{figure}

\lead{Occlusion diagnostic}At the default fixed mount, exhaustive search across 19 IK seeds fails to yield any trajectory with clear sight lines to both the load and all three fingertips across all sampled steps (arm links occlude target pixels in 242/248 die frames and 193/248 stapler frames). Jointly relocating the base and swapping opposing grasp faces completely eliminates arm occlusion in both tasks, passing all strict checks at $2.13$\,mm and $1.57$\,mm final error (Fig.~\ref{fig:installation}).

\section{Conversion Runtime}
\begin{figure}[t]\centering\includegraphics[width=\linewidth]{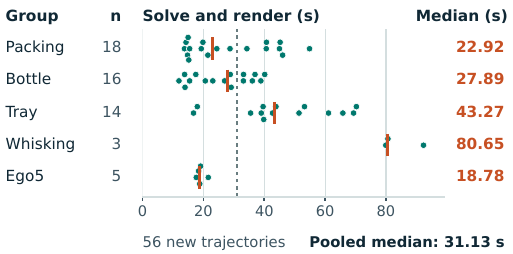}\caption{\textbf{Local conversion runtime across 56 new trajectories.} Dots show individual episodes; orange ticks mark task medians relative to the 31.13\,s pooled median.}\label{fig:timing}\end{figure}
On an Apple M5 (32\,GiB), generating and rendering all 56 newly synthesized trajectories requires a pooled median of \textbf{31.13\,s} per trajectory (IQR $18.30$--$42.99$\,s; $2.61$\,s compute per second of robot video, Fig.~\ref{fig:timing}). Simulation solving takes just $2.26$\,s at the median, whereas multi-view video rendering accounts for \textbf{88.89\%} of local wall time ($28.05$\,s), meaning state-only training pipelines can bypass rendering to cut local compute nearly ninefold. Production windows totaled 29\,min 51\,s (including parallel GPT 6.3 Astra API calls, automated schema retries, and verification checks).
\begin{figure*}[t]\centering
  \includegraphics[width=\linewidth]{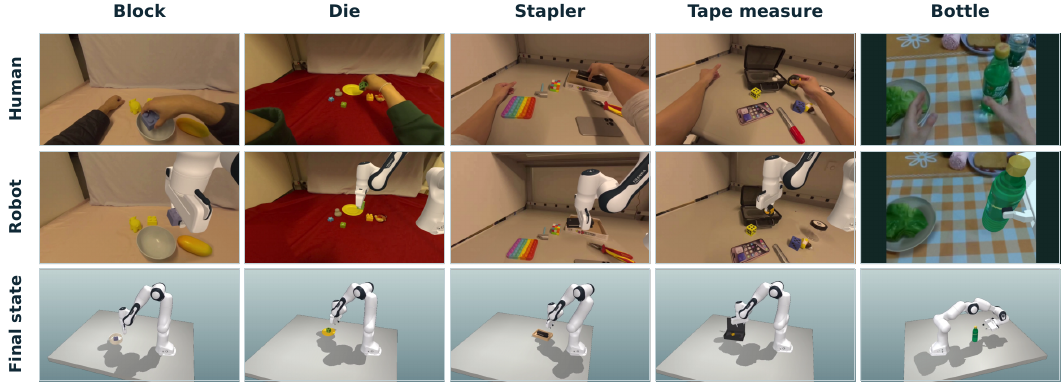}
  \caption{\textbf{Ego5 single-object benchmark.} Five independent objects (block, die, stapler, tape measure, and upright bottle) from public datasets show synchronized source, registered robot composite, and third-person final workcell state.}
  \label{fig:extension}
\end{figure*}

\section{Single-Object Benchmark and Cost}\label{sec:ego5}
\subsection{Ego5 Accuracy and Perturbation Sensitivity}
Across the 1,276 frames (30\,Hz) of Ego5 (Fig.~\ref{fig:extension}), all five nominal Panda replays sustain opposed contact and settle within 0.56\,mm of their fitted targets (Table~\ref{tab:ego5}). Adding domain randomization matches open-loop robustness on fixed tabletop objects (up to 27/30 strict passes for the die), while revealing narrow-clearance vulnerability on the tape measure case lid (11/30).
\tab{\begin{tabular*}{\linewidth}{@{\extracolsep{\fill}}lrrr@{}}
\toprule
Task & Drift (mm) & Offset (mm) & Strict / 30\\\midrule
Block in bowl & 0.21 & 0.15 & 26\\
Die on plate & 0.33 & 0.32 & 27\\
Stapler in tray & 0.19 & 0.19 & 25\\
Tape measure in case & 0.17 & 0.02 & 11\\
Bottle upright & 1.00 & 0.55 & 23\\\bottomrule
\end{tabular*}}{\textbf{Ego5 nominal accuracy and perturbed strict passes (out of 30 draws).}\label{tab:ego5}}

\subsection{End-to-End API Cost}
Table~\ref{tab:cost} audits every metered vision-language API request across the entire release at \$8/M uncached input, \$0.40/M cached input, and \$40/M output tokens. Generating all primary scene programs and performing matched inference ablations across 171 programs totals \textbf{1,141,714 tokens} and \textbf{\$13.97}.
\tab{\begin{tabular*}{\linewidth}{@{\extracolsep{\fill}}lrrr@{}}
\toprule
Stage & Programs & Metered tokens & Est.\ USD\\\midrule
Scene conversion & 66 & 677,366 & 10.16\\
Matched inference & 105 & 464,348 & 3.80\\\midrule
Total & 171 & 1,141,714 & \textbf{13.97}\\\bottomrule
\end{tabular*}}{\textbf{End-to-end vision-language API ledger.}\label{tab:cost}}

\section{Discussion and Conclusion}
Ego2Robot demonstrates that converting monocular human videos into multi-embodiment robot demonstrations requires neither brittle room-scale 3D reconstruction nor literal 1:1 wrist copying. Modeling physics strictly at active contacts while preserving real photographic plates halves visual localization error (11.11\% to 4.98\%) and generalizes across single arms, dual arms, and 16-DoF Allegro hands at \$13.97 total API cost.

\lead{Failure modes and practical design rules}Our stress tests isolate three actionable lessons for real-to-sim transfer: (1) articulated or narrow-clearance cavities (such as the tape measure case lid at 11/30 strict passes) remain far more sensitive to pose perturbations than open tabletop placements (25--27/30); (2) mounting offsets and opposing fingertip assignment must be optimized jointly with the object plan to avoid base limits and proximal arm occlusion; and (3) bypassing multi-view rendering cuts local synthesis runtime by nearly ninefold (2.26\,s median solve vs.\ 31.13\,s with rendering).

\lead{Scope and limitations}We note three current boundaries: (1) evaluations and closed-loop policy rollouts are currently performed in MuJoCo state simulation, and physical real-robot experiments remain to be supplemented in future work; (2) visual registration assumes largely static cameras and rigid payloads; and (3) egocentric composites retain natural upper-arm occlusion unless mounting offsets are adapted (Fig.~\ref{fig:installation}). Extending these verified multi-embodiment datasets to real-robot visuomotor deployment is our immediate next step.

\begingroup\raggedright\fontsize{7.8}{8.9}\selectfont\setlength{\bibsep}{1.6pt}
\balance
\bibliographystyle{unsrtnat}
\bibliography{references}
\endgroup

\end{document}